\documentclass[10pt,cameraready]{ieeeconf}

\usepackage{booktabs}
\usepackage{multirow}
\usepackage{tabularx}
\usepackage{capt-of}

\title{Beyond Attacker Identification: Robust Collaborative Perception via Benign Adversarial Perturbation}

\addauthor{Hantang Ye}{*}
\addauthor{Yi Yu}{*}
\makeatletter
\def\ieeeconf@affiliationmark@corresponding{\noexpand\textdagger}
\makeatother
\addauthor{Libing Wu}{corresponding}
\addauthor{Xinhai Yan}{whu}
\addauthor{Yizhou Wang}{whu}
\addauthor{Yajun Ma}{whu}
\addaffiliation{whu}{}{Wuhan University, Wuhan, China\\[2pt]
{\small\texttt{\{hantangye, yui1212, wu, yanxinhai, wyzdhr, yazjur\}@whu.edu.cn}}}
\firstcolumnfootnote{\textsuperscript{*} Hantang Ye and Yi Yu contributed equally to this work.}
\firstcolumnfootnote{\textsuperscript{\textdagger} Corresponding author: Libing Wu (\texttt{wu@whu.edu.cn}).}

\begin{document}

\maketitle

\begin{abstract}
In collaborative perception, connected vehicles transmit intermediate features to extend their individual sensing ranges and detect occluded objects. Adversarial perturbations to these features can propagate through fusion and degrade object detection. We propose \textbf{Benign Adversarial Perturbation} (BAP), a post-fusion defense that requires neither attacker identification nor a trusted ego feature. A lightweight generator learns bounded residuals from clean and attacked inputs while the detector remains frozen. On V2X-Sim with MeanFusion, BAP improves mAP@50 over No Defense by 37.93--50.15 points under standard attacks across the Include-Ego and Exclude-Ego regimes and by 17.05--57.72 points on four unseen attacks. Under adaptive attacks, BAP achieves 52.95--60.71 mAP@50 across all three attacker-selection regimes, exceeding the ego-only score of 48.82. Experiments on OPV2V and real-world V2V4Real further support applicability. Median V2X-Sim frame latency rises from 33.5 to 34.0\,ms.
\end{abstract}

\section{Introduction}

Collaborative perception extends individual sensing ranges through feature exchange, supporting connected autonomous driving \cite{v2vnet,where2comm,cp_survey}. However, a malicious agent may inject adversarial perturbations into shared features, corrupting the fused representation and degrading downstream detection \cite{tu2021adversarial,robosac,made,pasac}.

\begin{figure}[!t]
    \centering
    \includegraphics[width=\columnwidth]{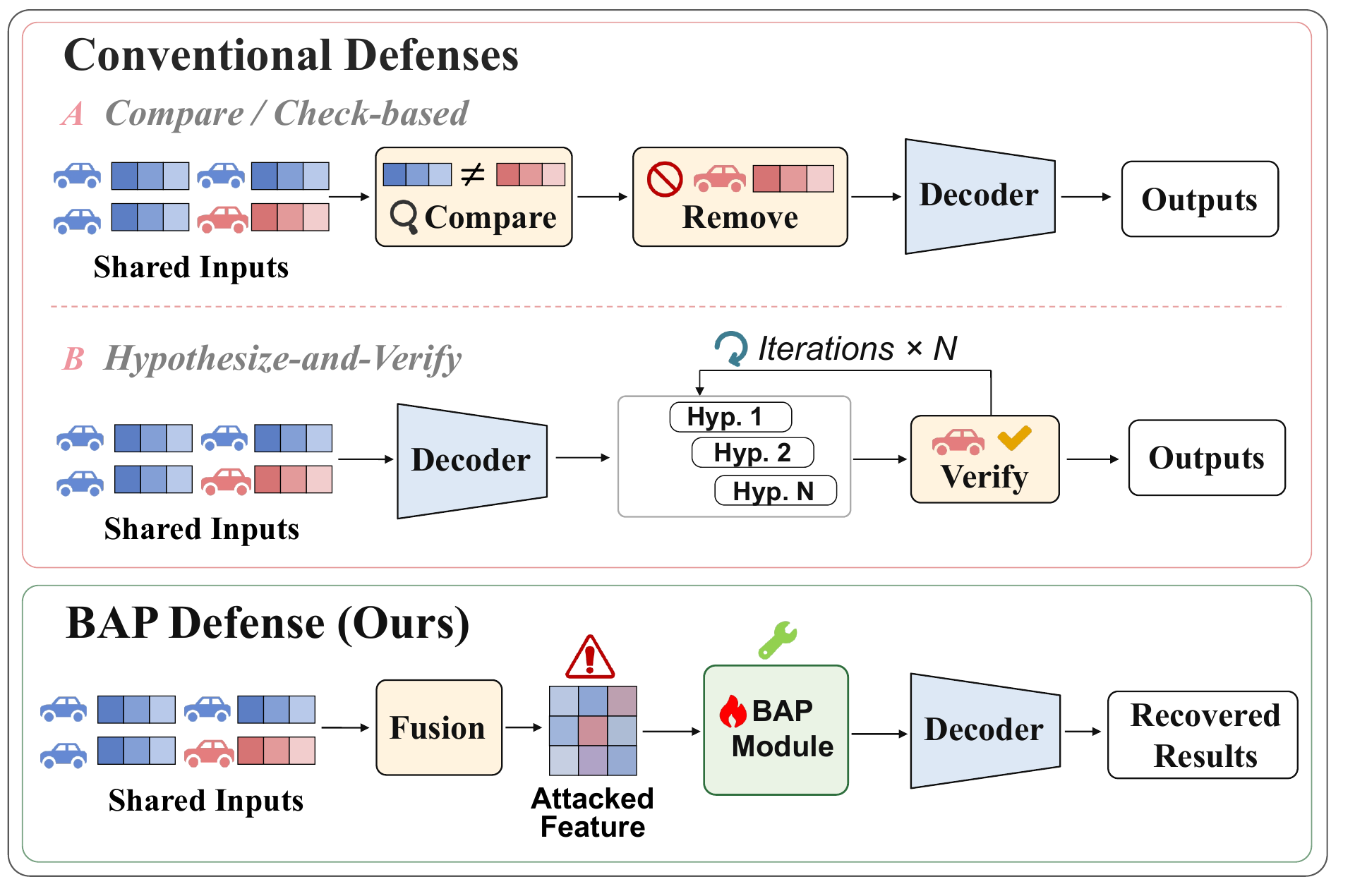}
    \caption{
    Conceptual comparison of collaborator-centric defenses and BAP. Conventional methods suppress collaborators identified as malicious, whereas BAP performs attribution-free repair on corrupted fused features.
    }
    \label{fig:bap_overview}
\end{figure}

As illustrated in Fig.~\ref{fig:bap_overview}, existing defenses mainly follow two collaborator-centric paradigms: \emph{compare-and-check} methods identify suspicious collaborators via cross-agent consistency or feature discrepancies \cite{made,lucia}, whereas \emph{hypothesize-and-verify} methods construct and verify candidate collaborator subsets \cite{robosac,pasac,prbi}. Both follow an identify-and-suppress principle, whose effectiveness depends on distinguishing compromised from benign collaborators. This becomes difficult when attackers vary across frames or ego features are corrupted \cite{zhang2024data}. Accepting corrupted features can impair detection, while rejecting benign collaborators discards complementary information. Even correctly identified attackers may observe regions occluded from the ego; suppressing their entire feature maps can sacrifice useful evidence. We instead focus on downstream detection recovery.

We propose \textbf{Benign Adversarial Perturbation} (BAP), which predicts bounded post-fusion residuals and is trained against ego-annotation detection losses rather than feature reconstruction. It preserves information exchange and aggregation and requires neither attack detection nor repeated decoding of candidate collaborator subsets.

Our contributions are as follows:
\begin{itemize}
    \item We reformulate collaborative perception defense as attribution-free, task-oriented post-fusion repair, enabling recovery without identifying compromised agents or assuming trustworthy ego features.
    \item We propose BAP, a lightweight input-adaptive generator that learns bounded corrections on paired clean and attacked scenes with a frozen detector.
    \item We evaluate standard, adaptive, and unseen attacks on V2X-Sim, study generalization across fusion backbones and the accuracy--latency trade-off, and extend evaluation to OPV2V and V2V4Real.
\end{itemize}

\begin{figure*}[!t]
    \centering
    \includegraphics[width=0.85\textwidth]{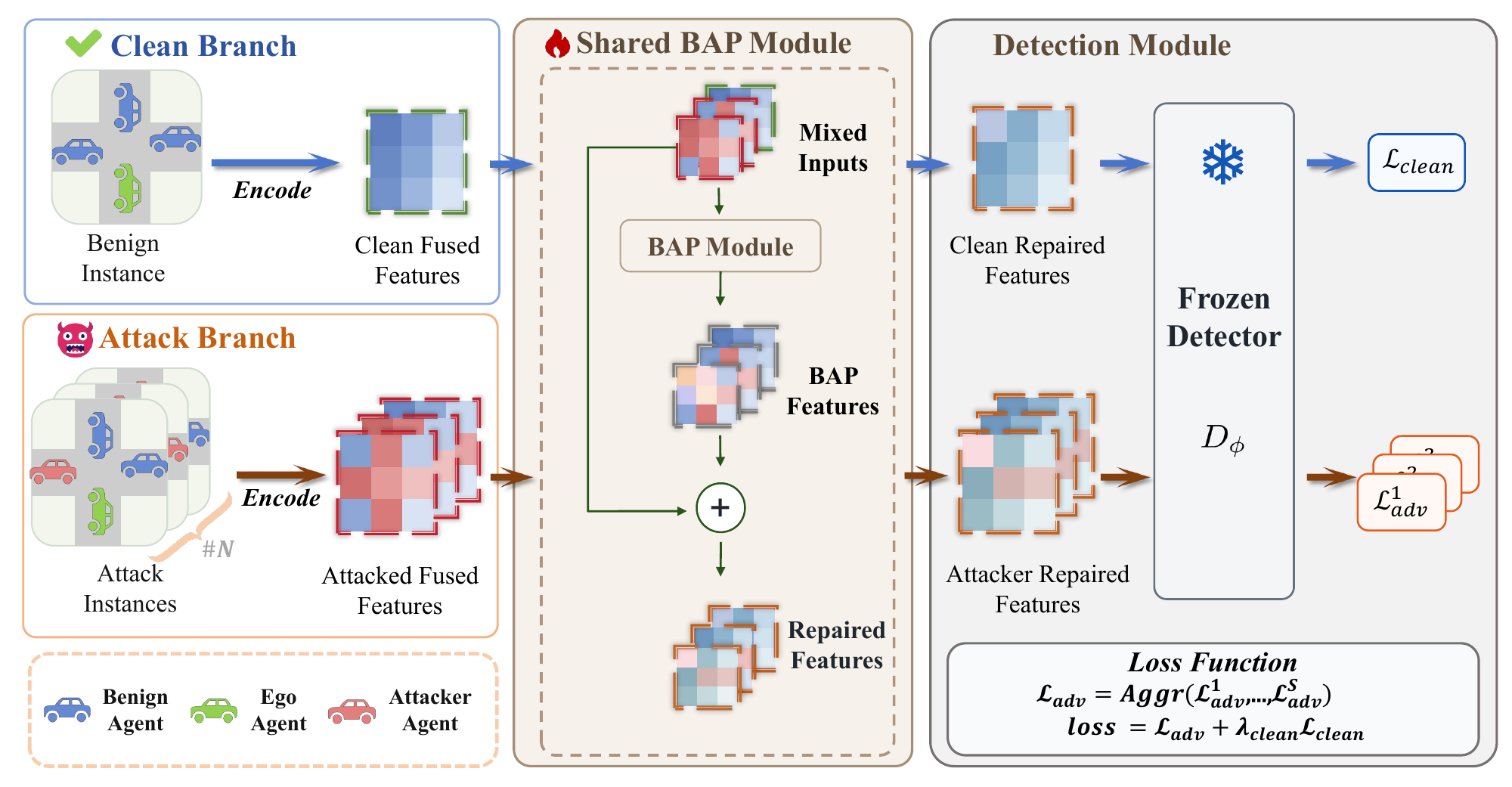}
    \caption{
    Training BAP on paired clean and attacked features. The shared generator predicts a residual for each input. The frozen detection head evaluates both branches against the same ego annotations. Only the generator receives parameter updates.}

    \label{fig:bap_training}
\end{figure*}

\section{Related work}

\noindent\textbf{Collaborative perception attacks and defenses.}
Intermediate fusion improves multi-agent perception \cite{v2vnet,disconet,li2022v2x,xu2022opv2v,xu2022v2x}, but feature-level attacks can corrupt downstream predictions \cite{tu2021adversarial,lucia,lin2025pretend,wang2026cp}. Existing defenses use consistency checks, feature filtering, or subset verification \cite{robosac,pasac,lucia,made,prbi}, often relying on collaborator reliability or attacker priors. BAP instead repairs post-fusion representations without explicit attacker attribution.

\noindent\textbf{Adversarial robustness and feature repair.}
Adversarial training can improve robustness but often requires costly retraining and trades off clean accuracy \cite{madry2018towards,zhang2019tradeoff}. Feature-space defenses modify feature statistics or suppress adversarial activations \cite{zhou2021mixstyle,li2022dsu,wang2025fsu,liao2018hgd,xie2019feature}, while FedBAP uses benign perturbations against backdoor triggers \cite{yan2025fedbap}. Unlike these methods, BAP learns bounded task-oriented residuals for corrupted multi-agent fused features without clean-feature reconstruction or retraining the detector.

\section{Preliminaries}

\subsection{Collaborative perception modeling}

Following standard intermediate-fusion collaborative perception \cite{v2vnet,disconet,li2022v2x}, consider $N$ connected agents, with agents indexed locally so that $0$ denotes the ego. At frame $t$, each agent encodes its local input as $F_i^t=E_{\theta}(x_i^t)\in\mathbf{R}^{C\times H\times W}$ and aligns it to the ego coordinate frame as $\bar{F}_i^t=\mathcal{T}_{i\rightarrow 0}(F_i^t)$. The aligned features are fused and decoded:
\begin{equation}
Z^t=\mathcal{A}(\bar{F}_0^t,\ldots,\bar{F}_{N-1}^t),
\quad \hat{Y}^t=D_{\phi}(Z^t).
\end{equation}
The post-fusion feature $Z^t$ provides a shared repair interface across fusion architectures.

\subsection{Threat model}

Let $\mathcal{M}^t\subseteq\{0,\ldots,N-1\}$ be the compromised agents at frame $t$. An attacker injects bounded perturbations into their intermediate features, leaving others unchanged. The attacked features and fused representation are
\begin{equation}
\begin{array}{c}
\bar{F}_{i,\mathrm{adv}}^t=\bar{F}_i^t+\delta_i^t,
\quad \|\delta_i^t\|_{\infty}\leq\epsilon,\\
Z_{\mathrm{adv}}^t=\mathcal{A}(\bar{F}_{0,\mathrm{adv}}^t,\ldots,\bar{F}_{N-1,\mathrm{adv}}^t).
\end{array}
\end{equation}
For uncompromised agents, $\delta_i^t=0$. For the standard evaluation, the attacker optimizes a method-specific objective $J_m$ on the unprotected detector,
\begin{equation}
\label{eq:standard_attack}
\max_{\{\delta_i^t\}_{i\in\mathcal M^t}}
 J_m\!\left(D_\phi(Z_{\rm adv}^t),\widetilde Y^t\right),
 \quad \|\delta_i^t\|_\infty\leq\epsilon .
\end{equation}
The reference $\widetilde Y^t$ comes from the frozen ego-only detector. Adaptive attacks (Sec.~\ref{sec:adaptive_attacks}) include BAP in the objective. 

The defender does not know $\mathcal{M}^t$ at inference. We evaluate three attacker-selection regimes: \emph{Fixed-Attacker}, where the same agent is compromised; \emph{Exclude-Ego}, where attackers are sampled from non-ego agents; and \emph{Include-Ego}, where ego features may also be compromised. Include-Ego removes the trusted-ego-feature assumption, but detector parameters and BAP execution remain trusted.

\begin{table*}[!t]
\centering
\caption{Robustness under standard feature-level attacks across three threat scenarios. Parenthesized values are absolute gains over No Defense in the
same setting. Excluding the reference rows, the best and
second-best results are shown in bold and underlined.
}
\label{tab:main_results}
\footnotesize
\setlength{\tabcolsep}{2.0pt}
\renewcommand{\arraystretch}{1.0}

\newcommand{\gain}[1]{\kern0.08em(+#1)}
\newcommand{\res}[2]{#1\gain{#2}}
\newcommand{\best}[2]{\textbf{\res{#1}{#2}}}
\newcommand{\second}[2]{\underline{\res{#1}{#2}}}

\begin{tabular*}{\textwidth}{@{\extracolsep{\fill}}llcccccc@{}}
\toprule
\multirow{2}{*}{\textbf{Threat Scenario}}
& \multirow{2}{*}{\textbf{Method}}
& \multicolumn{2}{c}{\textbf{PGD}}
& \multicolumn{2}{c}{\textbf{BIM}}
& \multicolumn{2}{c}{\textbf{CW-style}} \\
\cmidrule(lr){3-4}
\cmidrule(lr){5-6}
\cmidrule(lr){7-8}
&
& mAP@50$\uparrow$ & mAP@70$\uparrow$
& mAP@50$\uparrow$ & mAP@70$\uparrow$
& mAP@50$\uparrow$ & mAP@70$\uparrow$ \\
\midrule

& Upperbound
& 73.34 & 67.57
& 73.34 & 67.57
& 73.34 & 67.57 \\
& Lowerbound
& 48.82 & 46.31
& 48.82 & 46.31
& 48.82 & 46.31 \\

\specialrule{0.7pt}{2pt}{0pt}
\specialrule{0.3pt}{0pt}{2pt}

\multirow{7}{*}{Include-Ego}
& No Defense
& 30.27 & 28.92
& 29.75 & 28.60
& 18.69 & 16.53 \\
\cmidrule(lr){2-8}

& LUCIA
& \res{36.50}{6.23} & \res{34.55}{5.63}
& \res{36.81}{7.06} & \res{34.84}{6.24}
& \res{21.35}{2.66} & \res{19.48}{2.95} \\
& PASAC
& \res{49.41}{19.14} & \res{46.69}{17.77}
& \res{49.54}{19.79} & \res{46.72}{18.12}
& \res{38.51}{19.82} & \res{35.62}{19.09} \\
& ROBOSAC
& \second{56.43}{26.16} & \second{53.17}{24.25}
& \second{56.56}{26.81} & \second{53.12}{24.52}
& \second{56.78}{38.09} & \second{53.83}{37.30} \\
& MADE
& \res{49.81}{19.54} & \res{46.65}{17.73}
& \res{50.46}{20.71} & \res{47.14}{18.54}
& \res{39.57}{20.88} & \res{36.49}{19.96} \\
& PRBI
& \res{33.22}{2.95} & \res{31.85}{2.93}
& \res{32.51}{2.76} & \res{30.69}{2.09}
& \res{20.48}{1.79} & \res{18.33}{1.80} \\
\cmidrule(lr){2-8}

& \textbf{BAP (Ours)}
& \best{68.20}{37.93} & \best{60.97}{32.05}
& \best{68.56}{38.81} & \best{60.86}{32.26}
& \best{68.43}{49.74} & \best{60.05}{43.52} \\

\specialrule{0.7pt}{2pt}{0pt}
\specialrule{0.3pt}{0pt}{2pt}

\multirow{7}{*}{Exclude-Ego}
& No Defense
& 29.88 & 28.70
& 30.04 & 28.78
& 18.21 & 16.08 \\
\cmidrule(lr){2-8}

& LUCIA
& \res{50.27}{20.39} & \res{46.86}{18.16}
& \res{49.76}{19.72} & \res{46.69}{17.91}
& \res{31.66}{13.45} & \res{29.06}{12.98} \\
& PASAC
& \res{55.09}{25.21} & \res{51.83}{23.13}
& \res{56.33}{26.29} & \res{52.98}{24.20}
& \res{53.73}{35.52} & \res{49.86}{33.78} \\
& ROBOSAC
& \second{57.84}{27.96} & \second{54.32}{25.62}
& \res{57.50}{27.46} & \res{54.14}{25.36}
& \second{58.73}{40.52} & \second{55.33}{39.25} \\
& MADE
& \res{57.35}{27.47} & \res{53.76}{25.06}
& \second{59.38}{29.34} & \second{55.69}{26.91}
& \res{57.37}{39.16} & \res{53.62}{37.54} \\
& PRBI
& \res{37.21}{7.33} & \res{35.44}{6.74}
& \res{35.00}{4.96} & \res{33.65}{4.87}
& \res{21.75}{3.54} & \res{19.36}{3.28} \\
\cmidrule(lr){2-8}

& \textbf{BAP (Ours)}
& \best{68.67}{38.79} & \best{60.63}{31.93}
& \best{68.11}{38.07} & \best{60.93}{32.15}
& \best{68.36}{50.15} & \best{60.06}{43.98} \\

\specialrule{0.7pt}{2pt}{0pt}
\specialrule{0.3pt}{0pt}{2pt}

\multirow{7}{*}{Fixed-Attacker}
& No Defense
& 30.41 & 29.14
& 30.01 & 28.76
& 18.27 & 16.26 \\
\cmidrule(lr){2-8}

& LUCIA
& \res{51.96}{21.55} & \res{48.54}{19.40}
& \res{51.25}{21.24} & \res{47.93}{19.17}
& \res{32.77}{14.50} & \res{30.15}{13.89} \\
& PASAC
& \res{57.84}{27.43} & \res{55.46}{26.32}
& \res{58.13}{28.12} & \res{55.85}{27.09}
& \res{54.15}{35.88} & \res{51.27}{35.01} \\
& ROBOSAC
& \res{57.83}{27.42} & \res{54.70}{25.56}
& \res{57.19}{27.18} & \res{54.24}{25.48}
& \res{57.11}{38.84} & \res{54.35}{38.09} \\
& MADE
& \res{62.24}{31.83} & \res{59.93}{30.79}
& \res{62.96}{32.95} & \res{60.48}{31.72}
& \res{57.61}{39.34} & \res{55.28}{39.02} \\
& PRBI
& \best{68.91}{38.50} & \best{67.30}{38.16}
& \second{68.23}{38.22} & \best{65.56}{36.80}
& \best{70.05}{51.78} & \best{67.46}{51.20} \\
\cmidrule(lr){2-8}

& \textbf{BAP (Ours)}
& \second{67.98}{37.57} & \second{60.58}{31.44}
& \best{68.39}{38.38} & \second{61.12}{32.36}
& \second{68.47}{50.20} & \second{59.95}{43.69} \\

\bottomrule
\end{tabular*}

\end{table*}

\section{Method}

\subsection{Post-fusion repair}

BAP inserts a trainable generator $g_{\omega}$ between fusion and decoding. Given clean or corrupted fused features $Z_{\mathrm{in}}^t$, it predicts a bounded residual, clipped in our V2X-Sim implementation:
\begin{equation}
\begin{array}{c}
\Delta_{\omega}^t=g_{\omega}(Z_{\mathrm{in}}^t)
=\mathrm{clip}_{[-\beta,\beta]}(h_{\omega}(Z_{\mathrm{in}}^t)),\\
Z_{\mathrm{bap}}^t=Z_{\mathrm{in}}^t+\Delta_{\omega}^t,\quad
\hat{Y}_{\mathrm{bap}}^t=D_{\phi}(Z_{\mathrm{bap}}^t).
\end{array}
\end{equation}
The bound $\beta$ limits feature drift and helps preserve benign performance. The residual is a task-level correction, not the negative of the injected perturbation. 

Let $\ell(Z)=\mathcal{L}_{\mathrm{det}}(D_\phi(Z),Y_{\rm gt})$ denote the detection loss. For a sufficiently small correction $r$,
\begin{equation}
\ell(Z+r)\approx\ell(Z)+\nabla_Z\ell(Z)^\top r.
\end{equation}
A bounded residual opposing the local task gradient can decrease detection loss without reconstructing clean features. We call this correction a benign adversarial perturbation. The generator approximates input-dependent corrections without task gradients or labels at inference. This approximation motivates repair but provides no robustness guarantee. 

For V2X-Sim, we use a lightweight input-adaptive residual predictor:
\begin{equation}
h_{\omega}(Z)=\tanh\left(W_3\ast\Phi_2\left(\Phi_1(Z)\right)\right).
\end{equation}
Here, $\Phi_{\ell}(X)=\rho(\mathrm{BN}(W_{\ell}\ast X))$ for $\ell\in\{1,2\}$, where $W_1$ and $W_2$ are $3\times3$ convolutions and $W_3$ is a $1\times1$ convolution. Only the generator is trained; the entire detector remains frozen. 

\subsection{Dynamic attack case construction}

As shown in Fig.~\ref{fig:bap_training}, each training frame comprises a clean branch and multiple attack branches. Let $\mathcal{M}$ be the set of participating agents. For the $s$-th attack case, the compromised set $\mathcal{M}_s^t\subseteq\mathcal{M}$ is independently sampled across frames, allowing the compromised agents to vary even with a fixed count $K_s^t=|\mathcal{M}_s^t|$.

The clean branch fuses unmodified features. For each attack branch we sample $a_s^t=(m_s^t,\epsilon_s^t,\mathcal M_s^t)$, specifying the method, budget, and compromised set. We detach the no-fusion predictions from the computation graph and hold the resulting pseudo-labels $\widetilde Y^t$ fixed during perturbation optimization. PGD~\cite{madry2018towards} and BIM~\cite{kurakin2018adversarial} use flipped class labels derived from these predictions. Our CW-style attack~\cite{carlini2017towards} uses the class margin relative to the predicted class and projects perturbations onto the same $\ell_\infty$ ball.

The perturbations are generated as
\begin{equation}
\{\delta_{i,s}^t\}_{i\in\mathcal{M}_s^t}
=\mathcal{G}_{m_s^t}(\{\bar{F}_i^t\}_{i\in\mathcal{M}},\mathcal{M}_s^t,\widetilde Y^t;\epsilon_s^t),
\end{equation}
where $\mathcal{G}_{m_s^t}$ perturbs only agents in $\mathcal{M}_s^t$. The perturbed and benign features are then fused and repaired by the same generator. Each clean scene thus supplies corrupted variants with shared annotations. Sampling attack configurations exposes the generator to diverse corruption patterns without providing the compromised set or attack type at inference.

\subsection{Training targets and objective}

For each frame, the repair target is the ego ground truth
$Y_{\rm gt}=(C_{\rm gt},B_{\rm gt},M_{\rm reg})$, comprising anchor class labels, box regression targets, and a mask indicating which anchors contribute to regression. Clean and attacked inputs describe the same scene and share $Y_{\rm gt}$: perturbations change predictions, not true classes or locations.

Thus, the attacked branch penalizes missed vehicles even if the no-fusion detector also misses them, while the clean branch discourages unnecessary corrections.

For a fused feature $U$, write $P_\omega(U)=D_\phi(U+g_\omega(U))$. The two losses are

\begin{equation}
\label{eq:repair_losses}
\begin{array}{c}
\mathcal L_{\rm clean}=\mathcal L_{\rm det}(P_\omega(Z),Y_{\rm gt}),\\
\mathcal L_{\rm adv}^{a}=\mathcal L_{\rm det}(P_\omega(Z_{\rm adv}^{a}),Y_{\rm gt}).
\end{array}
\end{equation}
The pseudo-labels $\widetilde Y^t$ are used only to construct attacks, not to supervise repair. During training, gradients propagate through the frozen detector to the generator. Neither ground-truth nor pseudo-labels are needed at inference. Averaging over sampled configurations $\mathcal S$, we optimize
\begin{equation}
\label{eq:repair_objective}
\min_{\omega}\left[
\frac{1}{|\mathcal{S}|}\sum_{a\in\mathcal{S}}\mathcal{L}_{\mathrm{adv}}^a
+\lambda_{\mathrm{clean}}\mathcal{L}_{\mathrm{clean}}
\right],
\end{equation}
where $\lambda_{\mathrm{clean}}$ balances attack recovery and clean preservation. Task supervision permits different repaired representations that support correct detections, preserving useful evidence without element-wise clean-feature reconstruction. BAP adds one generator forward pass at inference.

\section{Experiments}

\subsection{Experimental setup}

\noindent\textbf{Dataset and backbones.}
Our primary benchmark is V2X-Sim \cite{li2022v2x}, with MeanFusion by default and MaxFusion, DiscoNet \cite{disconet}, and V2VNet \cite{v2vnet} for backbone evaluation.

\noindent\textbf{Baselines and settings.}
We compare BAP with LUCIA \cite{lucia}, PASAC \cite{pasac}, ROBOSAC \cite{robosac}, MADE \cite{made}, and PRBI \cite{prbi}, alongside Upperbound (benign collaboration), Lowerbound (ego-only perception), and No Defense (attacked collaboration without defense). We evaluate PGD, BIM, and CW-style attacks under all three regimes, using Include-Ego by default. Unless the attacker ratio is varied, we select one attacker per frame. Include-Ego samples from all agents and Exclude-Ego samples only from collaborators. Unless otherwise specified, PGD and BIM use $\epsilon=0.5$, step size $\alpha=0.1$, and 15 iterations. We report ego-agent mAP at IoU thresholds 0.5 and 0.7 (mAP@50/70). Additional implementation details are provided in Appendix~\ref{app:implementation}.

\subsection{Main results}

In Table~\ref{tab:main_results}, BAP outperforms all compared defenses in both dynamic regimes, improving mAP@50 by 37.93--50.15 points over No Defense and 8.73--12.00 points over the strongest competing defense. Under Include-Ego CW-style attacks, BAP recovers mAP@50/70 from 18.69/16.53 to 68.43/60.05. PRBI excels under Fixed-Attacker, consistent with its prior, while BAP remains competitive without assuming a known or stable compromised agent.

\subsection{Robustness against adaptive attacks}
\label{sec:adaptive_attacks}

For each attack and attacker-selection regime, we re-optimize the perturbations against the defended model. The adaptive objective replaces $D_\phi(Z_{\rm adv}^t)$ in Eq.~\eqref{eq:standard_attack} with $P_\omega(Z_{\rm adv}^t)$. Gradients pass through the entire detector and the generator. The attack budgets and all other settings remain unchanged.

\begin{table}[!t]
\centering
\caption{Robustness against standard and adaptive attacks on MeanFusion, measured by mAP@50/70 (\%).}
\label{tab:adaptive_attacks}
\footnotesize
\begin{tabular*}{\columnwidth}{@{\extracolsep{\fill}}llcc@{}}
\toprule
\textbf{Regime} & \textbf{Attack} & \textbf{Standard} & \textbf{Adaptive}\\
\midrule
\multirow{3}{*}{Include-Ego}
& PGD & 68.20/60.97 & 60.68/56.57\\
& BIM & 68.56/60.86 & 59.58/56.23\\
& CW-style & 68.43/60.05 & 53.04/48.63\\
\midrule
\multirow{3}{*}{Exclude-Ego}
& PGD & 68.67/60.63 & 60.71/56.24\\
& BIM & 68.11/60.93 & 59.23/56.17\\
& CW-style & 68.36/60.06 & 52.95/49.02\\
\midrule
\multirow{3}{*}{Fixed-Attacker}
& PGD & 67.98/60.58 & 59.58/55.45\\
& BIM & 68.39/61.12 & 58.94/56.29\\
& CW-style & 68.47/59.95 & 53.13/48.82\\
\bottomrule
\end{tabular*}
\end{table}

Adaptive attacks reduce BAP's mAP@50 to 52.95--60.71 (Table~\ref{tab:adaptive_attacks}), still above ego-only perception (48.82). The largest reduction occurs for Exclude-Ego CW-style, from 68.36 to 52.95. The corresponding adaptive mAP@70 values range from 48.63 to 56.57, also exceeding the ego-only reference of 46.31.

%
%

\subsection{Evaluation across fusion backbones}

\begin{table}[!t]
\centering
\caption{Robustness across fusion backbones under Include-Ego PGD, measured by mAP@50/70 (\%).}
\label{tab:bap_generalization_backbones_pgd}
\footnotesize
\setlength{\tabcolsep}{2.7pt}
\begin{tabular}{@{}lcccc@{}}
\toprule
\textbf{Backbone} & \textbf{Upper} & \textbf{Lower} & \textbf{No Defense} & \textbf{BAP} \\
\midrule
MeanFusion & 73.34/67.57 & 48.82/46.31 & 30.27/28.92 & \textbf{68.20/60.97} \\
MaxFusion  & 72.13/68.61 & 48.82/46.31 & 48.65/46.03 & \textbf{69.10/62.29} \\
DiscoNet   & 75.04/72.51 & 48.29/46.21 & 0.04/0.01   & \textbf{45.61/41.32} \\
V2VNet     & 74.55/72.14 & 32.85/30.04 & 21.11/18.82 & \textbf{56.81/53.78} \\
\bottomrule
\end{tabular}
\end{table}

BAP gains 20.45--45.57 mAP@50 points across backbones (Table~\ref{tab:bap_generalization_backbones_pgd}). MaxFusion approaches clean collaboration, with a remaining gap of 3.03 points, while V2VNet recovers from 21.11 to 56.81 mAP@50. Notably, DiscoNet shows the largest absolute improvement: BAP raises mAP@50/70 from 0.04/0.01 to 45.61/41.32, recovering substantial detection capability from severe feature corruption. These results support architectural flexibility while highlighting architecture-dependent recovery.

\subsection{Evaluation across datasets}
\label{sec:cross_dataset}

We further evaluate simulated OPV2V~\cite{xu2022opv2v} and real-world V2V4Real~\cite{xu2023v2v4real} using frozen PointPillars detectors with attention-based intermediate fusion (AttFuse). BAP is trained separately on each dataset. On sampled test frames, we follow the PGD attack settings and threat regimes in Table~\ref{tab:main_results}.

\begin{table}[!t]
\centering
\caption{Robustness across datasets, measured by BEV AP@50/70 (\%).}
\label{tab:cross_dataset}
\footnotesize
\begin{tabular*}{\columnwidth}{@{\extracolsep{\fill}}lcc@{}}
\toprule
\textbf{Setting} & \textbf{No Defense} & \textbf{BAP}\\
\midrule
\multicolumn{3}{@{}l}{\textit{OPV2V (simulated)}}\\
Clean & 94.59/89.34 & 93.97/88.86 \\
\midrule[0.3pt]
Include-Ego & 2.23/1.50 & \textbf{71.76/58.01} \\
Exclude-Ego & 52.22/30.94 & \textbf{90.14/79.17} \\
Fixed-Attacker & 52.45/33.31 & \textbf{90.79/79.37} \\
\midrule
\multicolumn{3}{@{}l}{\textit{V2V4Real (real-world)}}\\
Clean & 76.57/44.79 & 75.14/46.34 \\
\midrule[0.3pt]
Include-Ego & 0.01/$<\!0.01$ & \textbf{69.27/28.06} \\
Exclude-Ego & 0.02/$<\!0.01$ & \textbf{74.20/39.64} \\
Fixed-Attacker & 0.02/$<\!0.01$ & \textbf{74.61/37.98} \\
\bottomrule
\end{tabular*}
\end{table}

Under Include-Ego PGD, BAP raises AP@50 from 2.23 to 71.76 on OPV2V and from 0.01 to 69.27 on V2V4Real, with clean AP@50 drops of 0.62 and 1.43 points, respectively (Table~\ref{tab:cross_dataset}). In the Exclude-Ego and Fixed-Attacker regimes, OPV2V recovers more than 90 AP@50, while V2V4Real achieves more than 74 AP@50. Consistent improvements across threat regimes support BAP's applicability to simulated and real-world datasets when trained on the corresponding benchmark. Additional cross-dataset adaptive results are provided in Appendix~\ref{app:cross_dataset}.

\subsection{Robustness to attacker count and strength}

\begin{table}[!htb]
\centering
\caption{BAP under Include-Ego PGD at different attacker ratios and perturbation budgets. Entries give mAP@50/70 (\%).}
\label{tab:bap_generator_attack_ratio_strength}
\footnotesize
\begin{tabular*}{\columnwidth}{@{\extracolsep{\fill}}lccc@{}}
\toprule
\textbf{Attacker ratio} & $\epsilon=0.1$ & $\epsilon=0.3$ & $\epsilon=0.5$ \\
\midrule
10\% & 68.74/61.74 & 68.17/60.42 & 67.27/59.62 \\
30\% & 68.71/61.08 & 66.59/59.65 & 64.55/56.86 \\
50\% & 68.67/60.55 & 65.31/57.03 & 56.51/48.95 \\
\bottomrule
\end{tabular*}
\end{table}

Increasing the attacker ratio from 10\% to 50\% reduces mAP@50 by 0.07 points at $\epsilon=0.1$, but by 10.76 points at $\epsilon=0.5$ (Table~\ref{tab:bap_generator_attack_ratio_strength}). Despite the larger degradation, BAP retains 56.51 mAP@50 in the strongest tested setting.

\subsection{Ablation analysis}

\begin{figure}[!t]
    \centering
    \includegraphics[width=0.70\columnwidth]{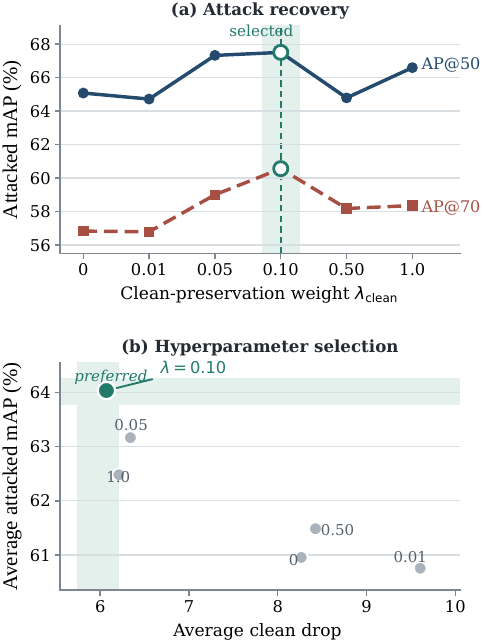}
    \caption{
    Effect of $\lambda_{\mathrm{clean}}$ on (a) PGD recovery and (b) the trade-off between recovery and clean accuracy.}
    \label{fig:ablation_lambda_clean}
\end{figure}

Figure~\ref{fig:ablation_lambda_clean} studies how the clean-preservation weight balances recovery and benign accuracy. Without clean supervision, the generator is not explicitly penalized for modifying uncorrupted features. The two smallest weights yield larger average clean drops and lower attack recovery than the selected value; further increasing the weight weakens recovery. The best observed trade-off occurs at $\lambda_{\mathrm{clean}}=0.10$, yielding 67.51/60.56 mAP@50/70 with clean drops of 5.83/6.31 points. We use this value by default. This ablation and Table~\ref{tab:main_results} use separate runs.

\subsection{Latency analysis}

\begin{figure}[!t]
    \centering
    \includegraphics[width=0.76\columnwidth]{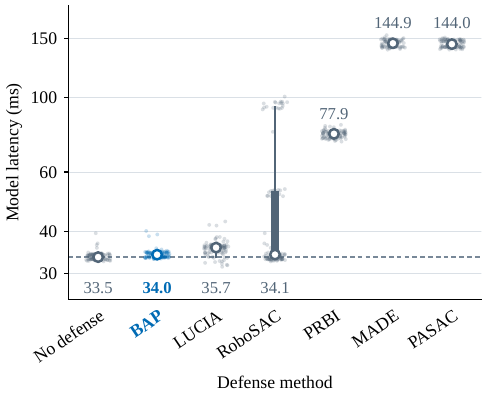}
    \caption{Frame latency (log scale). Dots show samples, circles mark medians, and thin and thick bars span P10--P90 and the IQR. The dashed line marks the no-defense median.}
    \label{fig:latency_core}
\end{figure}

BAP increases median frame latency by only 0.5\,ms (about 1.5\%), from 33.5 to 34.0\,ms (Fig.~\ref{fig:latency_core}). LUCIA and PRBI require 35.7 and 77.9\,ms, while MADE and PASAC exceed 140\,ms. ROBOSAC has a comparable median (34.1\,ms) but a markedly longer tail (95th percentile: 96.5 vs. 35.0\,ms for BAP). BAP applies one fused-feature correction, avoiding repeated downstream evaluations. Repair cost depends on feature shape, not the number of candidate subsets.

\subsection{Generalization to unseen attacks}

\begin{figure}[!tb]
    \centering
    \includegraphics[width=0.65\columnwidth]{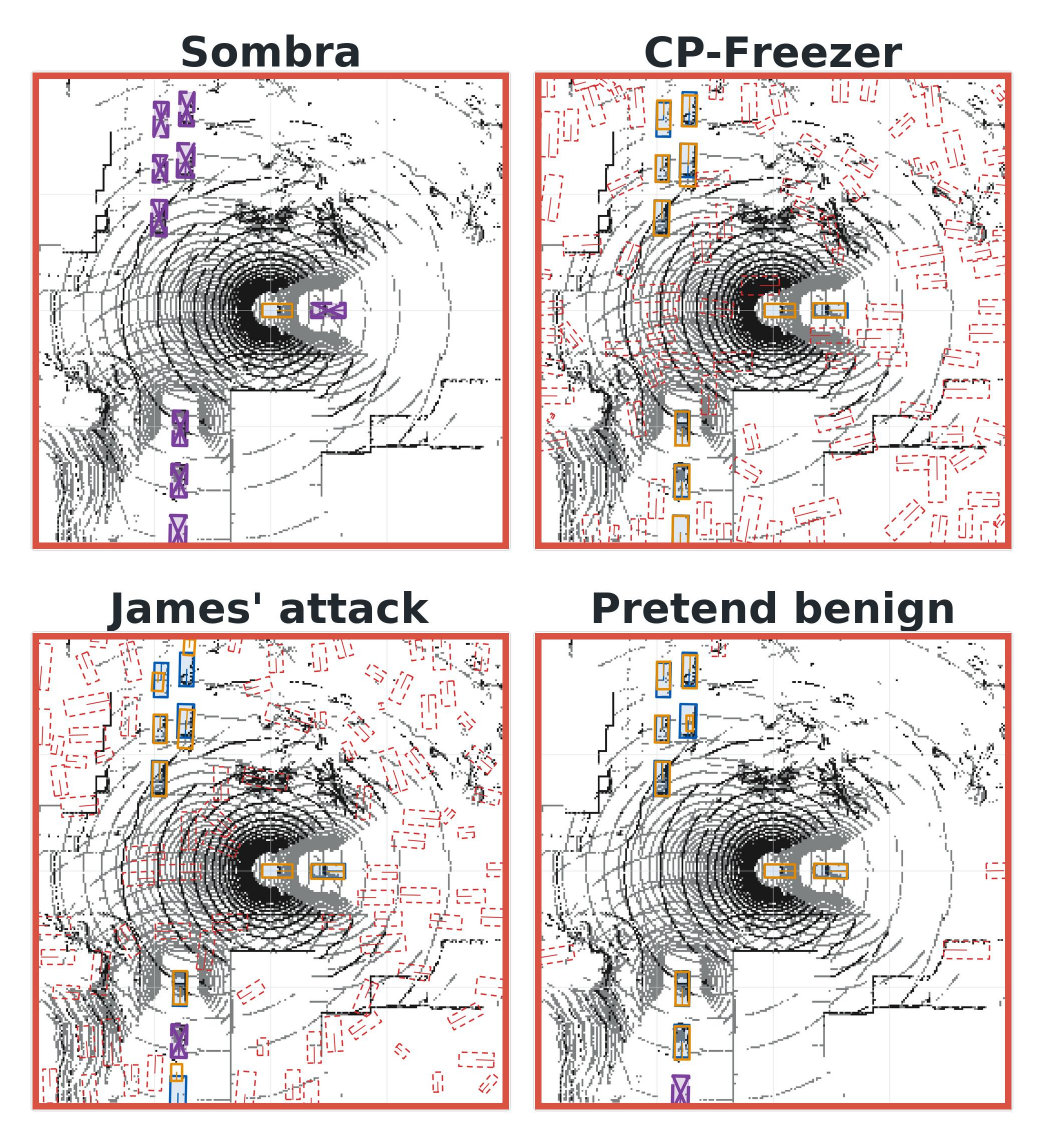}
    \caption{Qualitative results under four unseen attacks.
    Blue: ground truth;
    amber: predictions;
    red dashed: attack-induced false positives;
    purple crosses: eliminated objects.}
    \label{fig:visualize_new_attack}
\end{figure}

We test four unseen attacks (Table~\ref{tab:bap_unseen_attacks}, Fig.~\ref{fig:visualize_new_attack}): James' Attack \cite{tu2021adversarial}, SOMBRA \cite{lucia}, Pretend Benign \cite{lin2025pretend}, and CP-Freezer \cite{wang2026cp}.

\begin{table}[!t]
\centering
\caption{Unseen attacks. Parentheses show gains over No Defense in percentage points.}
\label{tab:bap_unseen_attacks}
\footnotesize
\setlength{\tabcolsep}{1pt}
\renewcommand{\arraystretch}{1.12}

\newcommand{\ugain}[1]{\kern0.08em(+#1)}
\newcommand{\ures}[2]{#1\ugain{#2}}
\newcommand{\ubest}[2]{\textbf{\ures{#1}{#2}}}

\begin{tabular}{lcccc}
\toprule
\multirow{2}{*}{\textbf{Attack}}
& \multicolumn{2}{c}{\textbf{No Defense}}
& \multicolumn{2}{c}{\textbf{BAP (Ours)}} \\
\cmidrule(lr){2-3}
\cmidrule(lr){4-5}
&
mAP@50$\uparrow$ & mAP@70$\uparrow$
& mAP@50$\uparrow$ & mAP@70$\uparrow$ \\
\midrule

James' Attack
& 28.94 & 27.75
& \ubest{67.03}{38.09} & \ubest{59.32}{31.57} \\

SOMBRA
& 10.21 & 9.99
& \ubest{42.88}{32.67} & \ubest{38.85}{28.86} \\

Pretend Benign
& 54.57 & 41.50
& \ubest{71.62}{17.05} & \ubest{61.23}{19.73} \\

CP-Freezer
& 15.36 & 12.81
& \ubest{73.08}{57.72} & \ubest{64.62}{51.81} \\

\bottomrule
\end{tabular}

\end{table}

Relative to No Defense, BAP gains 17.05--57.72 points on mAP@50 and 19.73--51.81 points on mAP@70. CP-Freezer yields the largest gains, from 15.36/12.81 to 73.08/64.62. Despite a 32.67-point gain, SOMBRA limits mAP@50 to 42.88. These results suggest transfer beyond training attacks, although recovery remains attack-dependent. The qualitative comparisons illustrate the spatial distribution of the remaining detection errors after repair.

\section{Conclusion}

BAP reframes collaborative perception defense as task-oriented post-fusion repair without attacker attribution, trusted ego features, or detector retraining. Its lightweight generator learns bounded corrections with a frozen detector, balancing attack recovery and clean accuracy.

On V2X-Sim, BAP improves mAP@50 by 37.93--50.15 points under dynamic threats and by 17.05--57.72 points against unseen attacks over No Defense. It retains 56.51 mAP@50 even when 50\% of agents are compromised under $\epsilon=0.5$. Experiments across fusion backbones validate its architectural flexibility, while dataset-specific evaluations on simulated OPV2V and real-world V2V4Real demonstrate its broader applicability. A single post-fusion correction avoids repeated subset evaluations and adds only 0.5\,ms median latency, supporting practical collaborative perception defense.

\bibliographystyle{IEEEtran}
\bibliography{references}

\clearpage
\appendix
\raggedbottom

This appendix provides implementation details, additional variant and backbone comparisons, cross-dataset adaptive evaluation, and qualitative examples for the main paper. Unless explicitly stated otherwise, BAP denotes BAP-Generator, the input-adaptive repair model used in the main paper. All AP values are percentages; differences are percentage points.

\section{Implementation details}
\label{app:implementation}

\subsection{V2X-Sim data and detector}
We use the preprocessed 3D detection split of V2X-Sim 2.0~\cite{li2022v2x}. The collaborative detector is trained on the official training split. BAP is trained using the validation split, while the held-out test split is used for evaluation. Table~\ref{tab:data} summarizes the data and preprocessing. MeanFusion is the default backbone; MaxFusion, DiscoNet~\cite{disconet}, and V2VNet~\cite{v2vnet} provide alternative aggregation architectures. For each backbone, the complete pretrained detector, including its encoder, fusion operator, decoder and detection head, remains frozen. BAP is inserted at the post-fusion interface, before decoding.

\par\medskip\noindent
\begin{minipage}{\columnwidth}
\centering
\captionof{table}{V2X-Sim dataset and preprocessing. Frame counts refer to synchronized multi-agent frames.}
\label{tab:data}
\begin{tabularx}{\columnwidth}{@{}lX@{}}
\toprule
Setting & Specification \\
\midrule
Scenes (train/val/test) & 80 / 10 / 10 \\
Frames (train/val/test) & 8,000 / 1,000 / 1,000 \\
Agents & Up to 6 per frame \\
Detection range & $[-32,32]\times[-32,32]\times[-3,2]$ m \\
Voxel size & $0.25\times0.25\times0.40$ m \\
BEV grid & $256\times256\times13$ \\
\bottomrule
\end{tabularx}
\end{minipage}
\par\medskip

\subsection{Repair parameterizations}
The main paper defines the bounded residual as $g_\omega(Z)=\mathrm{clip}_{[-\beta,\beta]}(h_\omega(Z))$. Here we examine three parameterizations of the residual predictor:
\begin{align}
h_{\rm Static}(Z)&=P_\omega,\label{eq:static}\\
h_{\rm Channel}(Z)&=\sigma(M_\omega)\odot P_\omega,\label{eq:channel}\\
h_{\rm Generator}(Z)&=\tanh(W_3*\Phi_2(\Phi_1(Z))),\label{eq:gen}
\end{align}
where $P_\omega$ is a learnable spatial template with the same shape as $Z$, $M_\omega\in\mathbb R^{C\times1\times1}$ contains channel logits, and $\sigma$ is the sigmoid. The gate is broadcast across spatial locations. Both template variants are sample independent. In the original channel-variant comparison, a sparsity regularizer on the sigmoid gates encourages channel selectivity~\cite{liu2017learning}; it is not part of the default generator objective.

For the default MeanFusion implementation, the generator uses $3\times3$ Conv$(256,128)$--BN--ReLU, $3\times3$ Conv$(128,128)$--BN--ReLU and $1\times1$ Conv$(128,256)$--Tanh. The output has the same shape as the fused feature. The residual budget is $\beta=0.1$ for all V2X-Sim variants. Static, Channel and Generator have 262,144, 262,400 and 475,904 trainable parameters, respectively. The additional capacity of Generator enables input-dependent correction without changing the frozen detector.

\subsection{Attack-distribution training}
During V2X-Sim training, we form a pool of 27 configurations from the Cartesian product of three attack objectives (PGD~\cite{madry2018towards}, BIM~\cite{kurakin2018adversarial}, and CW-style~\cite{carlini2017towards}), three budgets $\epsilon\in\{0.1,0.3,0.5\}$, and three attacker counts $K\in\{1,2,3\}$. Three feasible configurations are sampled uniformly without replacement per frame, with compromised identities drawn from all participating agents, including ego. Each attack uses 15 optimization steps and training step size $\max(0.01,0.25\epsilon)$, giving $0.025$, $0.075$ and $0.125$. PGD uses Gaussian initialization with standard deviation $\min(\epsilon,0.1)$ followed by projection; BIM and CW-style initialize from zero. All three use an element-wise $\ell_\infty$ constraint; CW-style uses a margin objective rather than a CW-$\ell_2$ optimizer.

Critically, the detached ego-only detector predictions are \emph{attack references}, used to construct flipped classification targets or class margins. They are not ground truth for BAP. After attack construction, each attacked branch and the clean branch use the same ego annotations $(C_{\rm gt},B_{\rm gt},M_{\rm reg})$ to evaluate the detector's classification and box-regression loss, as in Eqs.~\eqref{eq:repair_losses}--\eqref{eq:repair_objective}. Gradients from these losses propagate through the frozen detection layers into the trainable repair module. The mean attacked loss and clean loss are combined with $\lambda_{\rm clean}=0.10$.

\subsection{Optimization and checkpoint selection}
We use Adam with learning rate $10^{-3}$, batch size 1, zero weight decay, and MultiStepLR with milestones $\{20,40,60\}$ and factor 0.5. The reported variant study uses epoch-25 checkpoints; the 25-epoch schedule reaches only the first milestone, reducing the learning rate to $5\times10^{-4}$ after epoch 20. Checkpoints are saved each epoch; resuming training restores optimizer, scheduler and global-step states. We select the clean-preservation weight from $\{0,0.01,0.05,0.10,0.50,1.0\}$ using the validation trade-off, not the held-out test set. The separate sweep and the main-table run need not have identical sampled attackers.

\section{Evaluation protocols}
\label{app:protocol}

\subsection{Standard and adaptive attacks}
Unless otherwise specified, V2X-Sim evaluation uses one attacker per frame, $\epsilon=0.5$, step size $0.1$ and 15 iterations. Include-Ego and Exclude-Ego draw attacker identities from all agents and non-ego collaborators, respectively. Fixed-Attacker fixes dataset agent 0 and uses dataset agent 1 as ego before local ego-centric reindexing. Thus, the fixed attacker is not the locally indexed ego by construction.

For standard attacks, perturbations are optimized against the frozen unprotected collaborative detector, and the resulting attacked features are shared by the undefended and defended evaluations. For adaptive attacks, the perturbations are instead re-optimized against the complete defended computation:
\begin{equation}
\max_{\{\delta_i\}_{i\in\mathcal M}}
J_m\!\left(D_\phi(Z_{\rm adv}+g_\omega(Z_{\rm adv})),\widetilde Y\right),
\quad \|\delta_i\|_\infty\leq\epsilon .
\label{eq:adaptive}
\end{equation}
All other attack settings are unchanged. Gradients pass through fusion, repair (including the residual bound), and detection; model parameters are not updated by the attacker. Defender parameters and execution remain trusted, and arbitrary replacement of the fused tensor or compromise of BAP is outside the evaluated threat model.

\subsection{Metric and runtime measurements}
For V2X-Sim, we pool ego-centric BEV predictions over evaluated frames, sort by confidence, and greedily match each prediction to at most one ground-truth box in the same frame at the specified IoU. AP is computed from the interpolated precision--recall envelope. The single evaluated foreground class yields mAP@50 and mAP@70. Main comparisons use 1,000 held-out synchronized frames. The attacker-ratio grid and unseen-attack experiments use three fixed 100-frame test sequences (300 frames total); no checkpoint is fine-tuned on these subsets.

The reported V2X-Sim environment is RTX 3080 Ti (12 GB), Intel i9-10900X, 64 GB RAM, Ubuntu 20.04.6, Python 3.7.2, PyTorch 1.13.1, and CUDA 11.7. The original experimental protocol uses seed 7 and one training run per configuration, rather than reporting the best of repeated test runs.

For latency (Fig.~\ref{fig:latency_core}), we time a complete 100-frame test sequence with batch size 1 under standard Include-Ego PGD. Attack generation is excluded. The timer covers the post-attack model path, with CUDA synchronization immediately before and after timing each frame using \texttt{time.perf\_counter()}. No initial measured frames are discarded. P50 and P95 are computed across per-frame times. Static and Channel both have 33.6 ms median latency, compared with 33.5 ms without defense and 34.0 ms for Generator. Thus the input-adaptive variant adds 0.5 ms while substantially improving robustness.

\section{Additional V2X-Sim experiments}
\label{app:additional}

\subsection{Comparison across attacker-selection regimes}
Table~\ref{tab:variants} expands Table~\ref{tab:main_results} with the two sample-independent repair variants. Generator consistently outperforms both alternatives across all three threat regimes and all attack objectives. These results motivate using the input-adaptive model throughout the main paper rather than selecting variants separately for each threat.

\subsection{Full fusion-backbone comparison}
Table~\ref{tab:backbones} extends Table~\ref{tab:bap_generalization_backbones_pgd} from PGD to BIM and CW-style attacks, and reports the two template-based variants. The post-fusion module is trained for each frozen backbone using the same V2X-Sim attack distribution. BAP-Generator improves mAP@50 over the attacked undefended model by 20.45--45.57 points under PGD and 25.20--49.74 points under CW-style. MaxFusion is a notable exception to the general ranking: Channel slightly exceeds Generator under BIM (71.24/66.07 versus 70.65/64.16). On DiscoNet, Generator recovers from almost complete failure, yet remains below the ego-only reference. The repair interface is architecture compatible, but its recovery is not architecture invariant.

\subsection{Attacker ratio and perturbation strength}
Table~\ref{tab:ratio} extends Table~\ref{tab:bap_generator_attack_ratio_strength} by comparing all three variants on the same 300-frame subset. The same trained checkpoints are evaluated across the grid without retraining for individual budgets or ratios. At $\epsilon=0.1$, Generator retains 68.67--68.74 mAP@50 over 10--50\% compromised agents. Moving from 10\%/$\epsilon=0.1$ to 50\%/$\epsilon=0.5$ reduces mAP@50 by 57.60 and 55.79 points for Static and Channel, but by only 12.23 for Generator. This gap supports the role of input-dependent compensation under heterogeneous corruption.

\subsection{Transfer to unseen objectives}
We evaluate James' Attack~\cite{tu2021adversarial}, SOMBRA~\cite{lucia}, Pretend Benign~\cite{lin2025pretend}, and CP-Freezer~\cite{wang2026cp} on the same 300-frame subset. No unseen-attack samples are used to tune the repair parameters. Table~\ref{tab:unseen} complements Table~\ref{tab:bap_unseen_attacks} with Static and Channel. The generator is strongest for both IoU thresholds on all four attacks. SOMBRA remains the most difficult case in absolute mAP@50, while CP-Freezer shows the largest recovery. This is evidence of transfer across evaluated attack objectives, not a guarantee against arbitrary attacks.

\section{Additional cross-dataset evaluation}
\label{app:cross_dataset}
For OPV2V~\cite{xu2022opv2v} and V2V4Real~\cite{xu2023v2v4real}, we use frozen PointPillars detectors with AttFuse and dataset-specific BAP training. We sample 100 test frames per dataset. Under Include-Ego, adaptive PGD yields AP@50 of 20.99 and 66.34, respectively, compared with 71.76 and 69.27 under standard PGD. The different detector interfaces and training configurations preclude a controlled comparison between datasets.

\clearpage
\twocolumn[{
\begin{minipage}{\textwidth}
\centering
\footnotesize
\captionof{table}{Comparison of BAP variants under standard attacks on MeanFusion. Each entry is mAP@50/70 (\%). The BAP-Generator entries correspond to Table~\ref{tab:main_results}. Best results among the three variants are bold.}
\label{tab:variants}
\begin{tabular*}{\textwidth}{@{\extracolsep{\fill}}llccc@{}}
\toprule
Regime & Variant & PGD & BIM & CW-style \\
\midrule
\multirow{3}{*}{Include-Ego}
& Static & 54.71/51.83 & 54.05/50.88 & 49.54/44.06 \\
& Channel & 54.97/51.40 & 53.72/50.40 & 49.92/44.58 \\
& Generator & \textbf{68.20/60.97} & \textbf{68.56/60.86} & \textbf{68.43/60.05} \\
\midrule
\multirow{3}{*}{Exclude-Ego}
& Static & 53.56/50.50 & 53.50/50.49 & 49.24/43.83 \\
& Channel & 53.81/50.45 & 53.46/50.18 & 49.98/44.54 \\
& Generator & \textbf{68.67/60.63} & \textbf{68.11/60.93} & \textbf{68.36/60.06} \\
\midrule
\multirow{3}{*}{Fixed-Attacker}
& Static & 54.14/51.15 & 53.78/50.54 & 49.27/43.56 \\
& Channel & 54.12/50.78 & 53.51/50.10 & 49.49/44.25 \\
& Generator & \textbf{67.98/60.58} & \textbf{68.39/61.12} & \textbf{68.47/59.95} \\
\bottomrule
\end{tabular*}
\end{minipage}
\par\medskip
\begin{minipage}{\textwidth}
\centering
\footnotesize
\captionof{table}{Full backbone comparison under standard Include-Ego attacks. All entries are mAP@50/70 (\%). Upper and Lower are benign collaboration and ego-only references. Bold marks the best BAP variant for each attack and backbone.}
\label{tab:backbones}
\begin{tabular*}{\textwidth}{@{\extracolsep{\fill}}llccccc@{}}
\toprule
Backbone & Method & Upper & Lower & PGD & BIM & CW-style \\
\midrule
\multirow{4}{*}{MeanFusion}
& No Defense & \multirow{4}{*}{73.34/67.57} & \multirow{4}{*}{48.82/46.31} & 30.27/28.92 & 29.75/28.60 & 18.69/16.53 \\
& Static & & & 54.71/51.83 & 54.05/50.88 & 49.54/44.06 \\
& Channel & & & 54.97/51.40 & 53.72/50.40 & 49.92/44.58 \\
& Generator & & & \textbf{68.20/60.97} & \textbf{68.56/60.86} & \textbf{68.43/60.05} \\
\midrule
\multirow{4}{*}{MaxFusion}
& No Defense & \multirow{4}{*}{72.13/68.61} & \multirow{4}{*}{48.82/46.31} & 48.65/46.03 & 57.48/54.15 & 45.09/42.36 \\
& Static & & & 68.37/61.72 & 70.86/65.76 & 67.72/61.39 \\
& Channel & & & 68.94/62.09 & \textbf{71.24/66.07} & 68.15/61.56 \\
& Generator & & & \textbf{69.10/62.29} & 70.65/64.16 & \textbf{70.29/62.88} \\
\midrule
\multirow{4}{*}{DiscoNet}
& No Defense & \multirow{4}{*}{75.04/72.51} & \multirow{4}{*}{48.29/46.21} & 0.04/0.01 & 0.03/0.01 & 0.21/0.03 \\
& Static & & & 15.49/13.11 & 14.39/12.12 & 11.94/7.40 \\
& Channel & & & 15.26/13.10 & 14.17/11.86 & 11.80/7.19 \\
& Generator & & & \textbf{45.61/41.32} & \textbf{45.85/40.97} & \textbf{44.89/40.16} \\
\midrule
\multirow{4}{*}{V2VNet}
& No Defense & \multirow{4}{*}{74.55/72.14} & \multirow{4}{*}{32.85/30.04} & 21.11/18.82 & 20.47/18.32 & 15.09/10.70 \\
& Static & & & 41.14/38.48 & 40.19/38.03 & 39.13/31.81 \\
& Channel & & & 41.09/38.45 & 40.14/37.97 & 39.09/31.73 \\
& Generator & & & \textbf{56.81/53.78} & \textbf{56.29/53.73} & \textbf{56.30/50.90} \\
\bottomrule
\end{tabular*}
\end{minipage}
\par\medskip
}]

\par\medskip\noindent
\begin{minipage}{\columnwidth}
\centering
\footnotesize
\captionof{table}{Robustness to attacker ratio and perturbation strength under 15-step Include-Ego PGD on the 300-frame subset. Each entry gives mAP@50/70 (\%).}
\label{tab:ratio}
\setlength{\tabcolsep}{2pt}
\begin{tabular*}{\columnwidth}{@{\extracolsep{\fill}}ccccc@{}}
\toprule
Attacker ratio & $\epsilon$ & Static & Channel & Generator \\
\midrule
\multirow{3}{*}{10\%}
& 0.1 & 65.71/62.17 & 65.05/61.96 & 68.74/61.74 \\
& 0.3 & 60.54/57.18 & 60.16/56.54 & 68.17/60.42 \\
& 0.5 & 53.40/50.08 & 53.67/50.08 & 67.27/59.62 \\
\midrule
\multirow{3}{*}{30\%}
& 0.1 & 64.12/60.09 & 63.41/59.72 & 68.71/61.08 \\
& 0.3 & 46.47/43.25 & 46.93/43.33 & 66.59/59.65 \\
& 0.5 & 29.05/26.22 & 30.40/27.32 & 64.55/56.86 \\
\midrule
\multirow{3}{*}{50\%}
& 0.1 & 61.14/56.95 & 60.71/56.81 & 68.67/60.55 \\
& 0.3 & 28.97/26.61 & 30.45/27.99 & 65.31/57.03 \\
& 0.5 & 8.11/6.94 & 9.26/7.95 & 56.51/48.95 \\
\bottomrule
\end{tabular*}
\end{minipage}
\par\medskip

\par\medskip\noindent
\begin{minipage}{\columnwidth}
\centering
\footnotesize
\captionof{table}{Additional comparison on unseen attacks. Entries are mAP@50/70 (\%); best defended results are bold. The Generator and No Defense columns match Table~\ref{tab:bap_unseen_attacks}.}
\label{tab:unseen}
\setlength{\tabcolsep}{2pt}
\begin{tabular*}{\columnwidth}{@{\extracolsep{\fill}}lcccc@{}}
\toprule
Attack & No Defense & Static & Channel & Generator \\
\midrule
James' Attack & 28.94/27.75 & 52.67/49.40 & 52.40/48.91 & \textbf{67.03/59.32} \\
SOMBRA & 10.21/9.99 & 16.36/15.80 & 17.01/16.59 & \textbf{42.88/38.85} \\
Pretend Benign & 54.57/41.50 & 69.22/57.56 & 69.73/59.01 & \textbf{71.62/61.23} \\
CP-Freezer & 15.36/12.81 & 70.04/62.35 & 69.59/63.41 & \textbf{73.08/64.62} \\
\bottomrule
\end{tabular*}
\end{minipage}
\par\medskip

\newpage
\section{Additional controlled experiments}
\label{app:controls}
\subsection{Repair-module comparison}
On V2X-Sim Scene 8, we compare repair modules after PGD-only training for 25 epochs, using detector-only PGD evaluation. BAP has approximately 476K parameters and $\beta=0.1$. Table~\ref{tab:repair} includes HGD-style~\cite{liao2018hgd}, non-local and convolutional alternatives. These single-scene results are not directly comparable with Table~\ref{tab:main_results}.

\par\medskip\noindent
\begin{minipage}{\columnwidth}
\centering
\captionof{table}{Controlled repair-module comparison on Scene 8, under standard PGD.}
\label{tab:repair}
\begin{tabular*}{\columnwidth}{@{\extracolsep{\fill}}lcc@{}}
\toprule
Repair module & AP@50 & AP@70 \\
\midrule
HGD-style & 58.56 & 55.35 \\
Non-local & 73.03 & 68.38 \\
$1\times1$ convolution & 77.15 & 70.32 \\
$3\times3$ convolution & 74.13 & 66.93 \\
BAP-Generator & \textbf{78.99} & \textbf{75.03} \\
\bottomrule
\end{tabular*}
\end{minipage}
\par\medskip

\subsection{Clean performance by distance}
On clean Scene 8, AP@50/70 is 81.80/79.60 without repair and 80.71/76.58 with BAP. The drop is 0.19/0.19 points within 10 m and 5.58/5.68 points at 30 m or more, indicating greater sensitivity for long-range predictions.

\clearpage
\twocolumn[{
\begin{minipage}{\textwidth}
\centering
\begin{tabular}{@{}c@{\hspace{10pt}}c@{}}
\textbf{(a) Scene 96} & \textbf{(b) Scene 97} \\
\includegraphics[width=.47\textwidth,trim=39 0 0 0,clip]{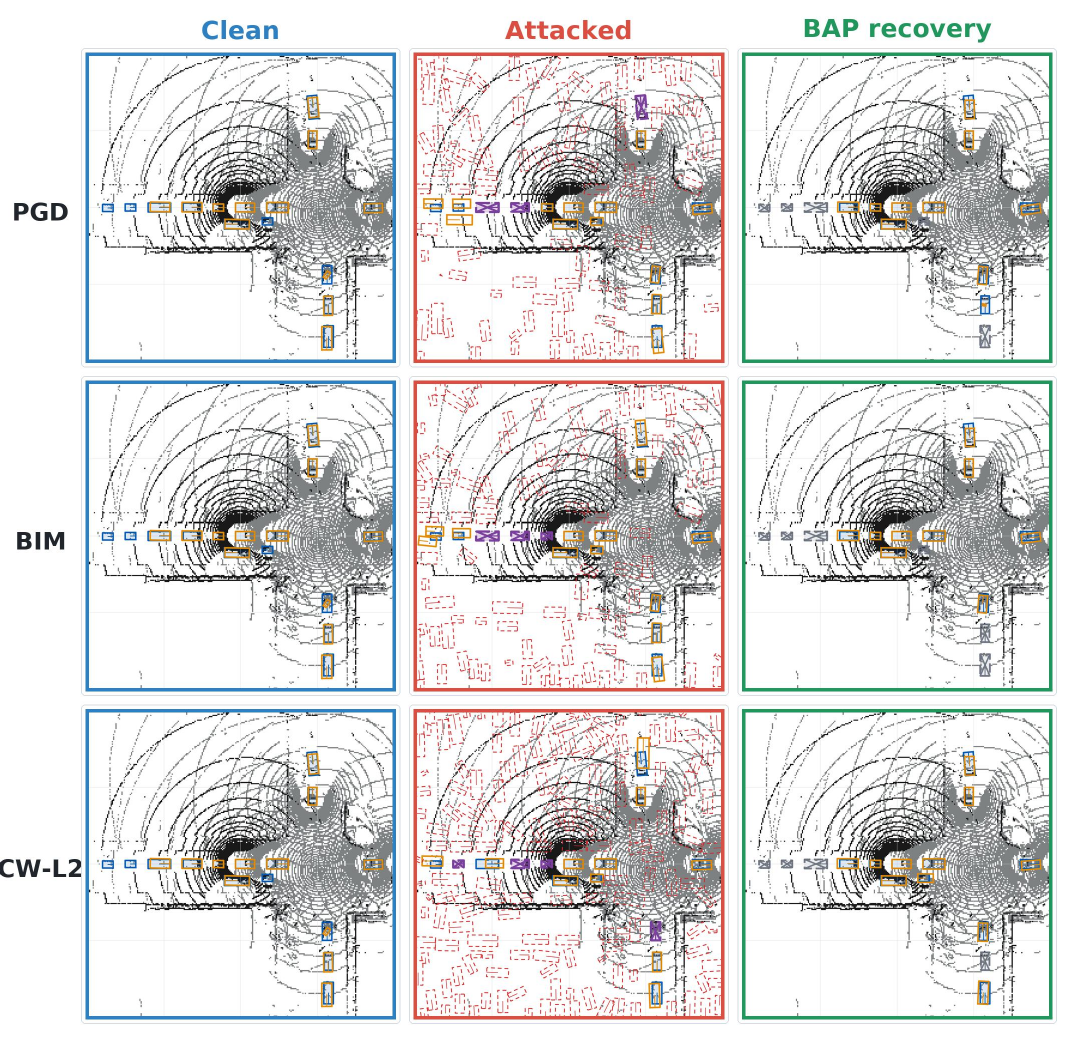} &
\includegraphics[width=.47\textwidth,trim=39 0 0 0,clip]{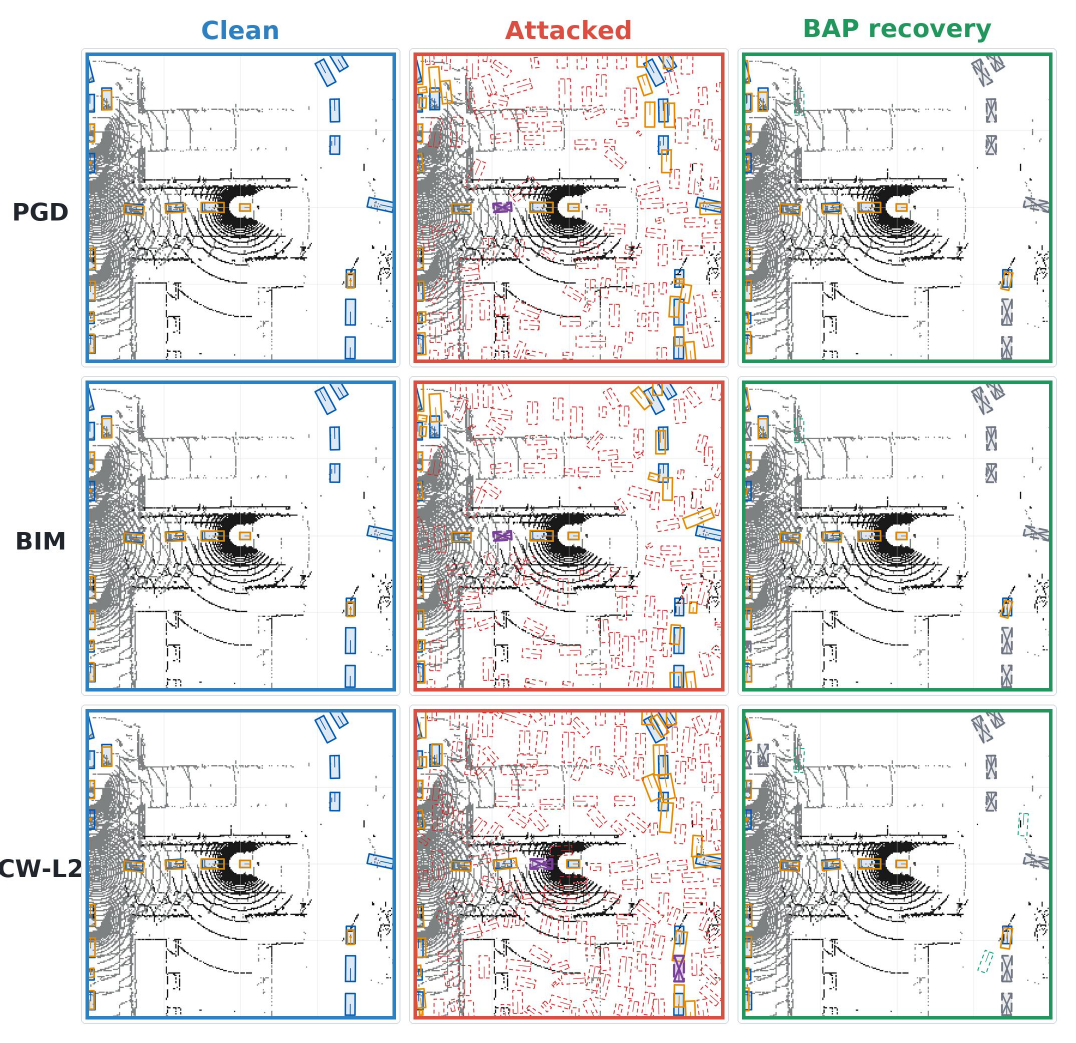}
\end{tabular}
\captionof{figure}{Qualitative BEV predictions for two test sequences. Rows, from top to bottom: PGD, BIM, and CW-style. Columns, from left to right in each grid: clean predictions, attacked predictions, and BAP recovery. Blue boxes denote ground truth, amber boxes predictions, red dashed boxes attack-induced false positives, and purple crosses eliminated objects.}
\label{fig:standard}
\end{minipage}
\par\medskip
}]

\section{Additional qualitative results}
\label{app:visualization}
Figure~\ref{fig:standard} shows two representative V2X-Sim test frames under PGD, BIM, and CW-style attacks, complementing the unseen-attack visualization in Fig.~\ref{fig:visualize_new_attack}. The middle column in each grid shows severe false positives and eliminated objects. The recovered predictions suppress many scattered detections and restore several previously missed vehicles. Some residual false positives and localization errors remain. The examples are qualitative and should be interpreted together with the full quantitative comparisons, not as a claim of exact reconstruction.

\end{document}